\documentclass[letterpaper,10pt,twocolumn]{IEEEtran}

\usepackage{tabularx}
\usepackage{graphicx}
\usepackage{amsmath,amssymb}

\usepackage{enumitem}
\usepackage[ruled, lined, linesnumbered, commentsnumbered, longend]{algorithm2e}

\AtBeginDocument{%
  }

\begin{document}
\pagestyle{empty}

\title{Flexible Language-Guided Event Detection for Multirobot Supervision}
\author{Richard Attfield, Elizabeth Croft, Kavindie Katuwandeniya, Hashini Senaratne, Dana Kuli\'c
\thanks{Richard Attfield and Dana Kuli\'c are with Monash University and CSIRO Robotics, Australia.}
\thanks{Elizabeth Croft is with the University of Victoria and Monash University, Canada.}
\thanks{Kavindie Katuwandeniya and Hashini Senaratne are with CSIRO Robotics, Australia.}
\thanks{This work has been submitted to the IEEE for possible publication. Copyright may be transferred without notice, after which this version may no longer be accessible.}
\vspace{-5mm}
}

\maketitle
\thispagestyle{empty}

\begin{abstract}
Supervising multirobot teams in complex environments requires operators to monitor multiple data streams to maintain situational awareness (SA) necessary for  effective mission execution. Event detection can support supervision by filtering raw sensor outputs into actionable cues, but existing approaches are often tied to fixed task-specific categories and require substantial labelled data to adapt to new tasks. This paper introduces a language-guided event-detection framework for multirobot supervision using a multimodal contrastive encoder. The method uses inclusionary and exclusionary language descriptions to classify robot observations and generate alerts without task-specific model retraining. The framework is evaluated using RGB observations in two experiments. A simulated user study ($n=32$) using fixed researcher-authored classes found improved artifact-reporting performance relative to a baseline detector and limited evidence of higher overall SA. An offline analysis of real-world robot observations found that LLM-generated classes produced a more favourable precision--recall trade-off than manual descriptions and performance comparable to the reported operating point of a task-specific DARPA Subterranean Challenge detector.
\vspace{-2mm}
\end{abstract}

\section{Introduction}
During tasks such as remote exploration, human-supervised semi-autonomous multirobot teams combine the advantages of robot autonomy with the high-level reasoning and adaptability of a human supervisor \cite{N.Robinson2022}. The supervisor’s role typically includes setting team objectives, role assignments and real-time monitoring and guidance, using a remote interface. To fulfill this role effectively, supervisors must monitor robot status information, environmental maps, and multiple sensor feeds simultaneously. As the number of robots increases, the resulting flow of data quickly exceeds the operator’s capacity, making effective supervision and the maintenance of situational awareness (SA) a significant challenge in human–supervisory multirobot teams (HSMRT) \cite{Schurr2007, A.Dahiya2023}.  

A common approach to address this challenge is autonomous event detection, where robots proactively report task-relevant changes such as object sightings, hazards, or failures \cite{KarenPetersen2014}. By shifting the monitoring burden from human to machine, event detection can reduce cognitive load while maintaining SA. However, current approaches are often constrained: they either rely on fixed, threshold-based methods that are difficult to adapt during deployment \cite{Feng2023}, or on supervised learning pipelines that require large, manually annotated datasets and lack flexibility in dynamic environments \cite{Tranzatto2022}. This limitation was evident in the recent DARPA Subterranean Challenge, a robotics competition where teams developed human-supervised robot teams to search complex underground environments~\cite{DARPA2021}. Even state-of-the-art teams achieved a maximum detection rate of only 58\% of all artifacts on the course, highlighting remaining limitations in robotic perception as well as the effects of cognitive overload and reduced supervisor situational awareness \cite{Chung2022}.

\begin{figure*}
  \includegraphics[width=\textwidth]{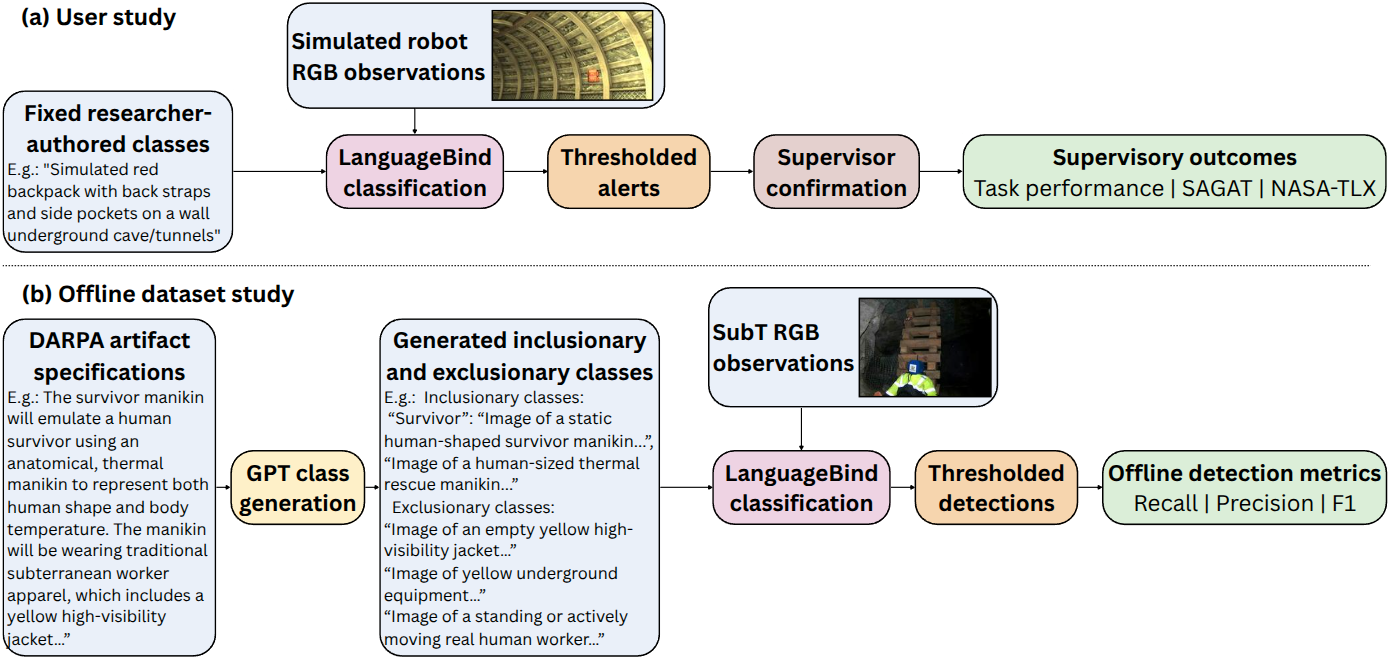}
  \caption{Overview of the two complementary evaluations. (a) The user study used fixed researcher-authored event classes and simulated RGB observations to generate supervisor alerts and evaluate task performance, SAGAT, and NASA-TLX. (b) The offline dataset study used GPT-generated inclusionary and exclusionary classes and real-world SubT RGB observations to evaluate detection performance and sensitivity to class-set composition and confidence threshold. Both experiments used the same LanguageBind-based classification formulation.}
  \label{fig:pipeline}
\end{figure*}

This paper proposes an event detection framework that uses a multimodal contrastive encoder to compare RGB robot observations with language-defined event classes. Inclusionary descriptions represent events of interest, while exclusionary descriptions represent plausible confounds and background scenery; alerts are generated when an inclusionary score exceeds a threshold. As illustrated in Fig.~\ref{fig:pipeline}, two experiments evaluate the same LanguageBind-based classification formulation: a user study evaluates the supervisory effects of fixed researcher-authored classes, while an offline dataset study evaluates GPT-generated classes and detection sensitivity on real-world observations.

The main contributions of this paper are as follows:

\begin{itemize}
    \item We propose a contrastive encoder-based framework for flexible, online event detection during multirobot supervision. The framework uses inclusionary and exclusionary language descriptions with thresholded semantic similarity scores to adapt the events detected without task-specific model retraining.
    \item We provide empirical evidence, through a controlled user study, that improved event-detection performance supports supervisor SA and task performance.
    \item We systematically evaluate formulaic and LLM-generated event class prompts on real-world SubT Challenge data, demonstrating that autonomously generated inclusionary and exclusionary classes achieve superior precision–recall trade-offs compared to manual descriptions and performance comparable to the reported operating point of a fine-tuned SubT baseline detector, without requiring task-specific retraining.
\end{itemize}

\section{Related Work} \label{section background}
Event detection identifies task-relevant occurrences within data streams~\cite{Hinze2009} and can support supervisory SA by directing attention to relevant environmental changes~\cite{KarenPetersen2014}. SA is defined as the perception of environmental elements, their comprehension in context, and the projection of their future status~\cite{Endsley1995}. Maintaining SA during multirobot supervision becomes increasingly difficult as the number of robots and volume of sensor data grow~\cite{Schurr2007,Atkeson2016,Senaratne2025}. While early event detection research focused largely on textual and symbolic data~\cite{Hu2022,Afyouni2022}, robotics and human--robot interaction (HRI) applications commonly use narrowly defined triggers, such as collisions~\cite{Franzel2021} or predefined system anomalies~\cite{ChirayilNandakumar2024,Willibald2025}. Rule-based supervisory frameworks can compose temporal and logical event relationships~\cite{Branding1994,Alferes2006,An2020}, but their rigid definitions limit adaptation to new environments and tasks.

The DARPA Subterranean (SubT) Challenge illustrates the challenges associated with multirobot supervision: robot teams searched complex underground environments for artifacts such as survivors, backpacks, and fire extinguishers~\cite{DARPA2021}, with supervisors often becoming bottlenecks when validating detections~\cite{Chung2022,Otsu2020}. The most successful teams reported only 58\% of course artifacts despite encountering up to 85\%~\cite{Chung2022}. Most teams used supervised learning pipelines for artifact detection trained predominantly on RGB data~\cite{Agha2021,Terry2020,Ohradzansky2021}, requiring up to 40,000 labelled images~\cite{Tranzatto2022,Hudson2021}. Their dependence on task-specific training and fixed artifact definitions motivates more adaptable detection methods that reduce both missed and spurious alerts.

LLMs offer greater semantic flexibility through few- and zero-shot reasoning~\cite{Brown2020,Kojima2022}, supporting applications including textual event detection~\cite{Silverman2024}, anomaly detection~\cite{Elhafsi2023}, uncertainty estimation~\cite{Ren2023}, and robotic planning~\cite{Dorbala2024,Zhang2024}. However, these approaches commonly convert nonverbal observations into text before LLM analysis, adding an intermediate processing stage and limiting access to information in the raw sensor input. Multimodal contrastive encoders instead align language and sensor observations in a shared embedding space~\cite{Girdhar2023,Zhu2023}, enabling direct classification using semantically defined event classes.

Positive and negative language prompts provide a means of specifying target concepts and alternatives in vision--language embedding spaces. Maximum Concept Matching (MCM) uses alignment with textual descriptions of in-distribution classes for zero-shot out-of-distribution (OOD) detection~\cite{Ming2022}, while CLIPN learns negation-aware representations to reject unknown inputs~\cite{Wang2023}. Outlier Exposure trains with auxiliary outlier examples~\cite{Hendrycks2019}, whereas Envisioning Outlier Exposure uses an LLM to generate potential outlier labels without actual outlier images~\cite{Cao2024}. These methods are evaluated as image-level OOD detectors on benchmark datasets; they do not examine robot observations, supervisor-facing alerts, or human supervisory outcomes. Building on this principle, we apply inclusionary and exclusionary descriptions to multirobot event detection, evaluating LLM-generated classes on real-world robot observations and fixed classes in a controlled supervisory user study.

\section{Proposed Approach}
\subsection{Language-guided event detection using a multimodal encoder} 
\label{section:data synthesis}
We propose a flexible event detection approach that leverages a multimodal encoder to convert RGB images from robot cameras into human-interpretable alerts. The key idea is to frame detection as a language matching problem: instead of relying on fixed, pre-trained object categories, operators describe events or objects of interest. The encoder evaluates the similarity between incoming sensor data and these linguistic descriptions, allowing the system to flag relevant events during operation.. In this work, we focus on RGB image inputs. This formulation enables rapid adaptation to new mission requirements, reduces dependence on fine-tuned models, and supports operators’ SA by filtering raw sensor streams into concise, task-relevant signals.  

In our approach, short natural language strings (hereafter event classes) are used to represent events that are significant to the task or supervisor. These classes serve as semantic templates for the encoder to evaluate, enabling the system to highlight important data segments with event/object labels. Event classes are grouped into two categories: inclusionary classes that describe events or objects of interest (e.g., ``red backpack”, ``danger”), and exclusionary classes that capture irrelevant or misleading cases (e.g., “empty tunnel,” “blurred frame”) to suppress false positives. While false negatives represent missed detections, false positives can distract the supervisor and degrade SA, making both categories critical for balancing precision and recall. Inclusionary classes may range from concrete visual descriptions to more semantic terms such as ``emergency" or ``critical", allowing supervisors to define objectives that match their role and mission priorities.

At the interface, data frames from the robots’ sensors are passed into the encoder together with the event classes. The model outputs a set of normalised softmax scores representing the similarity between the data and each class. Image--language dot products correspond to cosine similarities scaled by 100, equivalent to a fixed softmax temperature of $T=0.01$ across all experiments. A confidence threshold is then applied: if one or more inclusionary class scores exceed this threshold, the corresponding labels are attached to the frame and presented to the supervisor. Exclusionary classes influence these scores indirectly because all classes share the same softmax normalization: when the data resembles an exclusionary class, its higher probability reduces the relative scores assigned to the inclusionary classes, helping to suppress false positives. Adjusting the confidence threshold changes the precision--recall trade-off; however, its effect depends on class-set composition, and the two should be selected jointly for the desired operating regime, as examined in Section~\ref{Sec: offline analysis}.

This event detection pipeline is outlined in Algorithm~\ref{alg:event-detection}. We employ LanguageBind \cite{Zhu2023}, a multimodal encoder that embeds language and RGB observations in a shared space.

\begin{algorithm}
    \SetKwInOut{KwIn}{Inputs}
    \SetKwInOut{KwOut}{Output}
    
    \KwIn{
        \textit{Inclusionary} classes $\mathcal{I} = \{I_1, I_2, \dots, I_n\}$ \\
        \textit{Exclusionary} classes $\mathcal{E} = \{E_1, E_2, \dots, E_m\}$ \\
        Data frame $D_k$ \\
        Confidence threshold $\tau$
    }
    \KwOut{Supervisor output}

    \ForEach{incoming data frame $D_k$}{
        Compute unnormalised image--class similarity scores: \\
        $z_c=f(D_k,c)=\mathbf{e}_{D_k}^{\mathsf{T}}\mathbf{e}_c,\quad c\in\mathcal{I}\cup\mathcal{E}$ \\

        Compute softmax scores, normalised over all classes: \\
        $\sigma(c) = \frac{e^{z_c}}{\sum_{c' \in \mathcal{I} \cup \mathcal{E}} e^{z_{c'}}}, \quad c \in \mathcal{I} \cup \mathcal{E}$ \\

        Initialise label set $\mathcal{L}_k \leftarrow \emptyset$ \\

        \ForEach{$I_i \in \mathcal{I}$}{
            \If{$\sigma(I_i) > \tau$}{
                Add $I_i$ to $\mathcal{L}_k$ \\
            }
        }

        \If{$\mathcal{L}_k \neq \emptyset$}{
            Assign label set $\mathcal{L}_k$ to $D_k$ \\
            Send labelled frame $D_k$ to supervisor \\
        }
    }

    \caption{Event detection using a multimodal encoder with inclusionary and exclusionary classes. Inclusionary classes are used to generate alerts when a threshold is exceeded. Exclusionary classes reduce false positives by lowering the softmax scores of inclusionary classes when the input resembles an exclusionary category.}
    \label{alg:event-detection}
\end{algorithm}

\subsection{Event class formulation using an LLM} 
\label{section:event class formulation}
Given a stream of sensor data, the detection accuracy of the method outlined in Section \ref{section:data synthesis} is determined by the general performance of the model and the language classes for classification. While fine-tuning of the model could be used to improve the system performance for a given task, this would require foreknowledge of the mission and environment as well as training data. In addition, relying purely on the supervisor to construct sets of inclusionary and exclusionary classes for the model could become an exhaustive task, as well as requiring a degree of understanding of the classification process. Therefore, we consider an autonomous approach to class generation using ChatGPT \cite{OpenAI2023}.  

Utilising an LLM reduces the level of input required of the supervisor by taking a high-level overview of the task and environment and autonomously generating the required event class list. Additionally, the broad knowledge base of an LLM potentially allows such models to identify important elements within the environment that the supervisor may have overlooked or failed to include in their description. The LLM can also generate exclusionary descriptions representing plausible visual or semantic confusers for each target event. A one-shot prompting approach is used, with the model initially prompted with an explanation of the task, its role, and an example event class. By providing examples to illustrate desired outputs, one-shot prompting has been shown to improve GPT reasoning abilities \cite{Si2022}. With GPT prompted and ready for user input, this input may then be provided in the form of task and environment descriptions along with any specific outputs desired by the supervisor. Desired events/objects are used to form inclusionary classes, while corresponding exclusionary classes are generated to describe potential causes of false positives as well as other artifacts the supervisor specifically wants to disregard. Panel~(b) of Fig.~\ref{fig:pipeline} illustrates this process using an abbreviated DARPA survivor specification and examples of the corresponding inclusionary and exclusionary classes generated by GPT.

\section{Event detection during HSMRT - user study} \label{sec: user study protocol}
A controlled user study in a simulator environment modelled on the DARPA SubT Challenge was conducted to evaluate the impact of the proposed detection method on operator performance and cognitive measures relevant to HSMRT. Three simulated subterranean environments were created, each containing 20 artifacts across five classes (survivor manikins, backpacks, fire extinguishers, trash cans, and pipe valves) and several hazard signs (general hazards, explosives, and high voltage). Each mission lasted 10–15 minutes, during which participants supervised two robots performing autonomous exploration. Each participant completed all missions, with each mission assigned to one of three detection conditions. Participants were responsible for (i) detecting and reporting artifacts according to the assigned condition, (ii) monitoring the robot-generated map, and (iii) watching for hazards in the robots' camera feeds. A short demo scenario preceded the main trials. Three detection conditions were assigned to the three scenarios in a random order: (1) the proposed language-guided method, (2) a baseline autonomous detector whose recall and false positive rates were calibrated to match the performance reported for a YOLO-based SubT detector \cite{Kottege2024}, ensuring that the simulated alerts reflected realistic detection behaviour observed in real-world SAR deployments, and (3) a manual reporting condition without autonomous assistance.

\begin{figure}[h]
    \centering
    \includegraphics[width=1\linewidth]{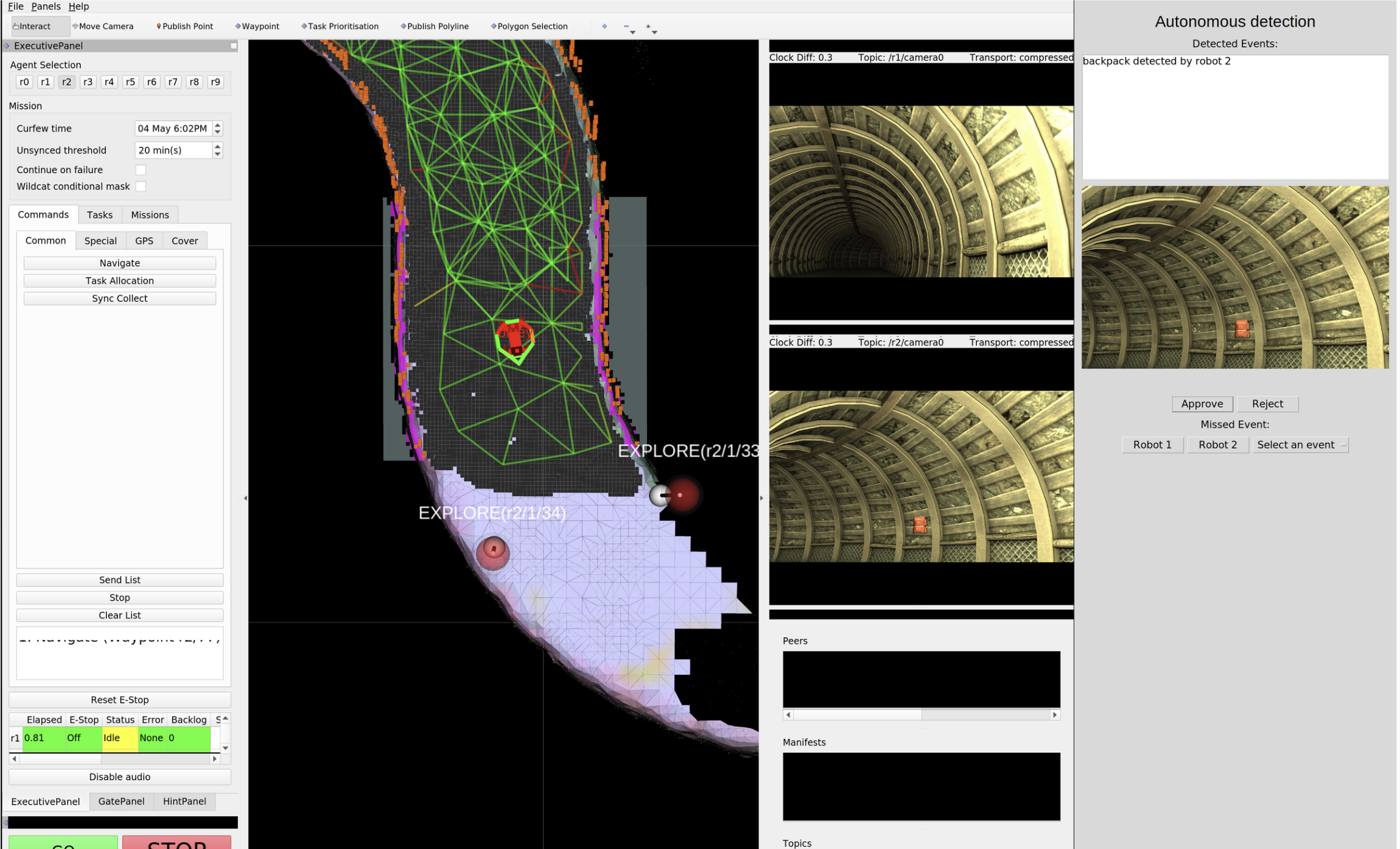}
    \caption{Simulator interface, including robot-generated map, camera feeds, and artifact detection panel. The detection panel includes a list of autonomous detections (artifact label and robot) awaiting review as well as the corresponding image. Users may accept or reject these detections, or manually report detections using the buttons below.}
    \label{fig:Interface+maps}
    \vspace{-2mm}
\end{figure}

Fig.~\ref{fig:Interface+maps} shows the simulator interface, which displayed a live map, two adjustable camera views (allowing users to select from the front, back, and side cameras of either robot), and a detection panel allowing participants to accept, reject, or manually log artifacts. Repeated autonomous alerts for the same event were suppressed until the robot had moved at least 3\,m from its previous alert position, typically allowing two to three alerts per artifact. The proposed language-guided method used six inclusionary classes (five object-level artifact descriptions and one semantic “danger” class) and five exclusionary classes to reduce false positives. In this user study, these class descriptions were hand-crafted by the researchers, capturing key visual properties of the artifacts such as colour, shape, and position, along with general environment descriptions used as exclusionary classes (e.g., “underground cave/tunnel” and “tunnel wall, ceiling, or floor”). The “danger” class was defined as a simple semantic description (“hazard, warning, danger”) intended to capture visually salient indicators of risk in the environment. These classes were chosen as a simple, representative configuration to isolate the effects of the detection framework on user performance and SA; the effects of class structure and automated generation are examined separately in Section \ref{section:event class formulation}. The manual condition required participants to log artifacts without automated support.

Detection performance was evaluated using recall and precision for both autonomous alerts and participant reports. SA was assessed using the Situational Awareness Global Assessment Technique (SAGAT) \cite{Endsley1998}, targeting perception (e.g., current robot states), comprehension (e.g., proximity to hazards), and projection (e.g., future robot locations). Three quizzes per scenario were triggered when robots reached predefined locations, ensuring even spacing and comparable context across participants. After each scenario, perceived workload was measured using the NASA Task Load Index (NASA-TLX) questionnaire \cite{Hart1988}.

We hypothesised that (H1) the language-guided method would match or exceed baseline recall while reducing false positives; (H2) improved detection accuracy would translate into superior participant artifact reporting performance; (H3) reduced false positives and semantic hazard detection would improve SA compared to other methods; and (H4) higher precision autonomous detection would reduce cognitive workload.

The study was approved by our institutional ethics review board. A power analysis based on previously reported SAGAT and workload effect sizes \cite{Hultin2019} indicated a required sample of 32 participants. Thirty-two participants (22–69 years, $M=31.5$) were recruited. Participants had varying levels of general robotics experience ($M=3.2$, $SD=1.2$ on a 5-point scale; 7 low (1–2), 7 moderate (3), 18 high (4–5)), but were largely unfamiliar with the experiment's simulator environment ($M=1.8$, $SD=1.2$; 24 low, 3 moderate, 5 high).

\subsection{User study results} \label{sec: user study results}
\begin{figure}
    \centering
    \includegraphics[width=1\linewidth]{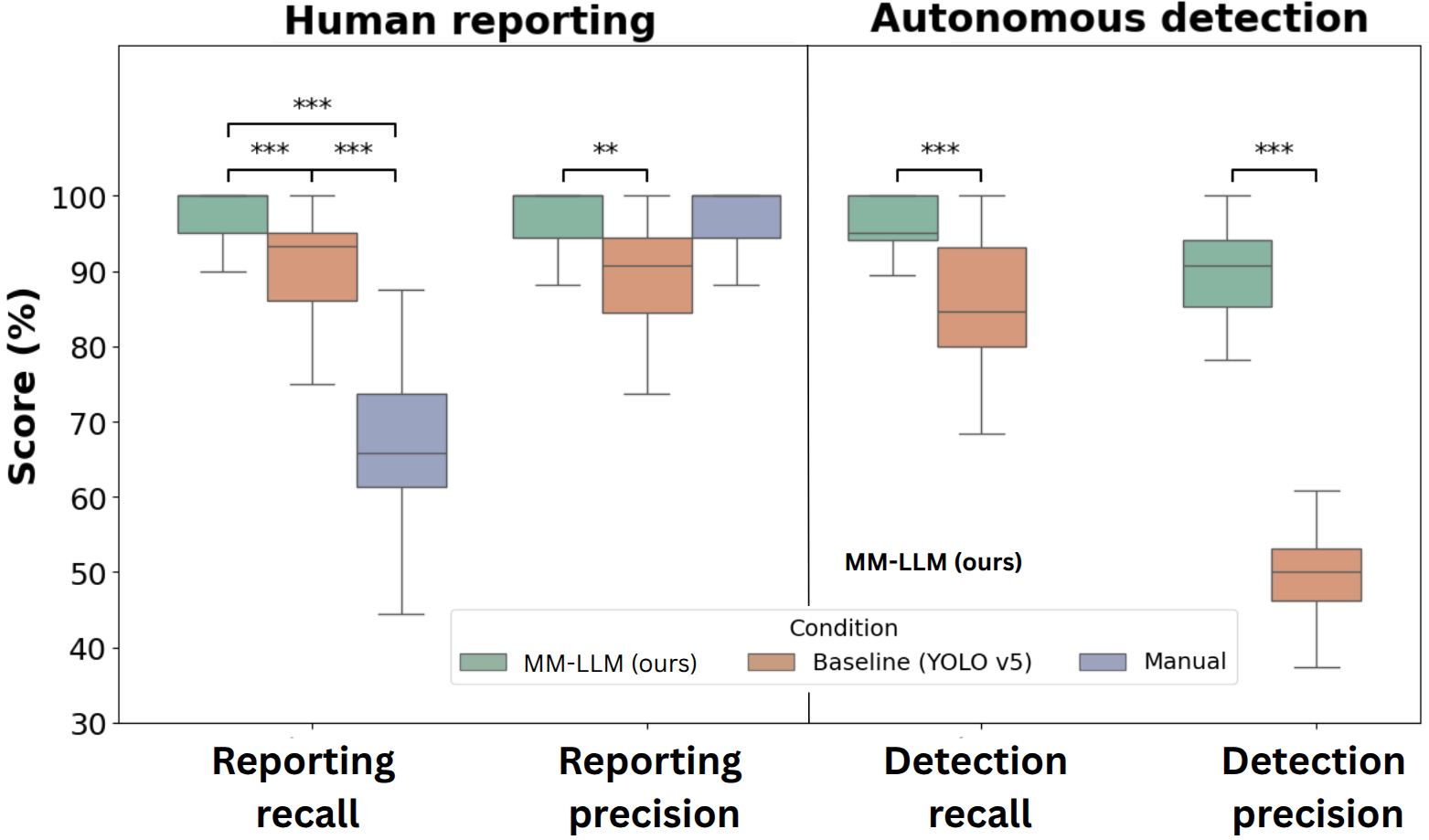}
    \caption{Left panel: participants' recall and precision scores when logging artifact detections. Right panel: the recall and precision scores of the two autonomous detection methods.}
    \label{fig:detections_boxplots}
    \vspace{-1mm}
\end{figure}

\begin{figure}
    \centering
    \includegraphics[width=1\linewidth]{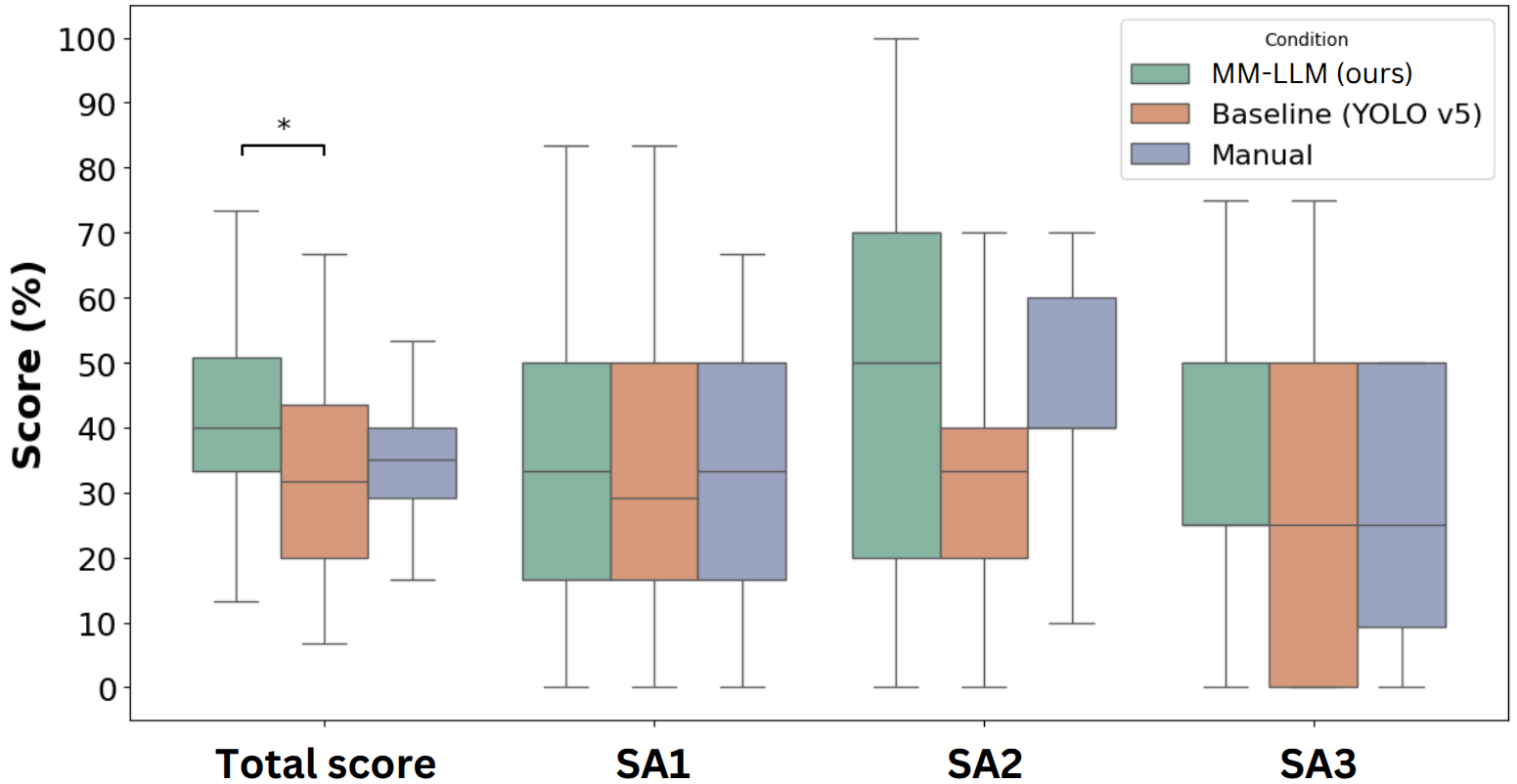}
    \caption{Average SAGAT test scores, including the total scores and three awareness levels (perception, comprehension and projection).}
    \label{fig:SAGAT_boxplots}
    \vspace{-1mm}
\end{figure}

The results of this user study are shown in Figs. \ref{fig:detections_boxplots} and \ref{fig:SAGAT_boxplots}. Repeated measures analysis of variance (RM-ANOVA) and paired $t$-tests were used as the primary analyses, with Greenhouse--Geisser correction where sphericity was violated. Non-parametric Friedman and Wilcoxon signed-rank tests were used as robustness checks for outcomes showing departures from normality. Pairwise comparisons were Bonferroni-corrected within each outcome. Additional Bonferroni corrections were applied across the three exploratory SAGAT-level omnibus tests and, separately, across the six NASA-TLX dimensions. Reported 95\% confidence intervals for paired mean differences are not multiplicity-adjusted; intervals for recall, precision, and SAGAT percentages are expressed in percentage points. Cohen's $d_z$ is reported for paired $t$-tests and partial eta squared ($\eta_p^2$) for RM-ANOVA.

Fig. \ref{fig:detections_boxplots} shows the detection performance of the two autonomous detection methods (right panel), as well as the participants' artifact-reporting performance (left panel). The language-guided method achieved higher detection recall ($96.2\pm3.9\%$) than the baseline ($86.0\pm7.6\%$; 95\% CI $[7.35,13.17]$, $d_z=1.27$, $p<0.001$), and higher detection precision ($89.9\pm6.0\%$ versus $49.3\pm5.9\%$; 95\% CI $[37.44,43.65]$, $d_z=4.70$, $p<0.001$). Participants received an average of 40 alerts with the language-guided method versus 64 with the baseline, including true and false positives. Participants also achieved higher artifact-reporting recall with the language-guided method than with the baseline ($98.1\pm3.0\%$ versus $90.6\pm8.4\%$; 95\% CI $[4.28,10.86]$, $d_z=0.84$, $p_{\mathrm{adj}}<0.001$) and higher reporting precision ($95.7\pm5.8\%$ versus $89.7\pm7.8\%$; 95\% CI $[2.63,9.38]$, $d_z=0.65$, $p_{\mathrm{adj}}=0.003$). Participants also reported more artifacts when using either the language-guided method ($p_{\mathrm{adj}}<0.001$) or the baseline method ($p_{\mathrm{adj}}<0.001$) compared to the manual method ($67.4\pm14.3\%$). However, no significant differences were observed between the manual condition (reporting precision $94.5\pm10.2\%$) and either autonomous method in terms of reporting precision. The relatively high manual reporting precision may reflect the more deliberate nature of manual reporting, where participants actively select artifacts rather than confirm automated detections.

\begin{figure}[h]
    \centering
    \includegraphics[width=1\linewidth]{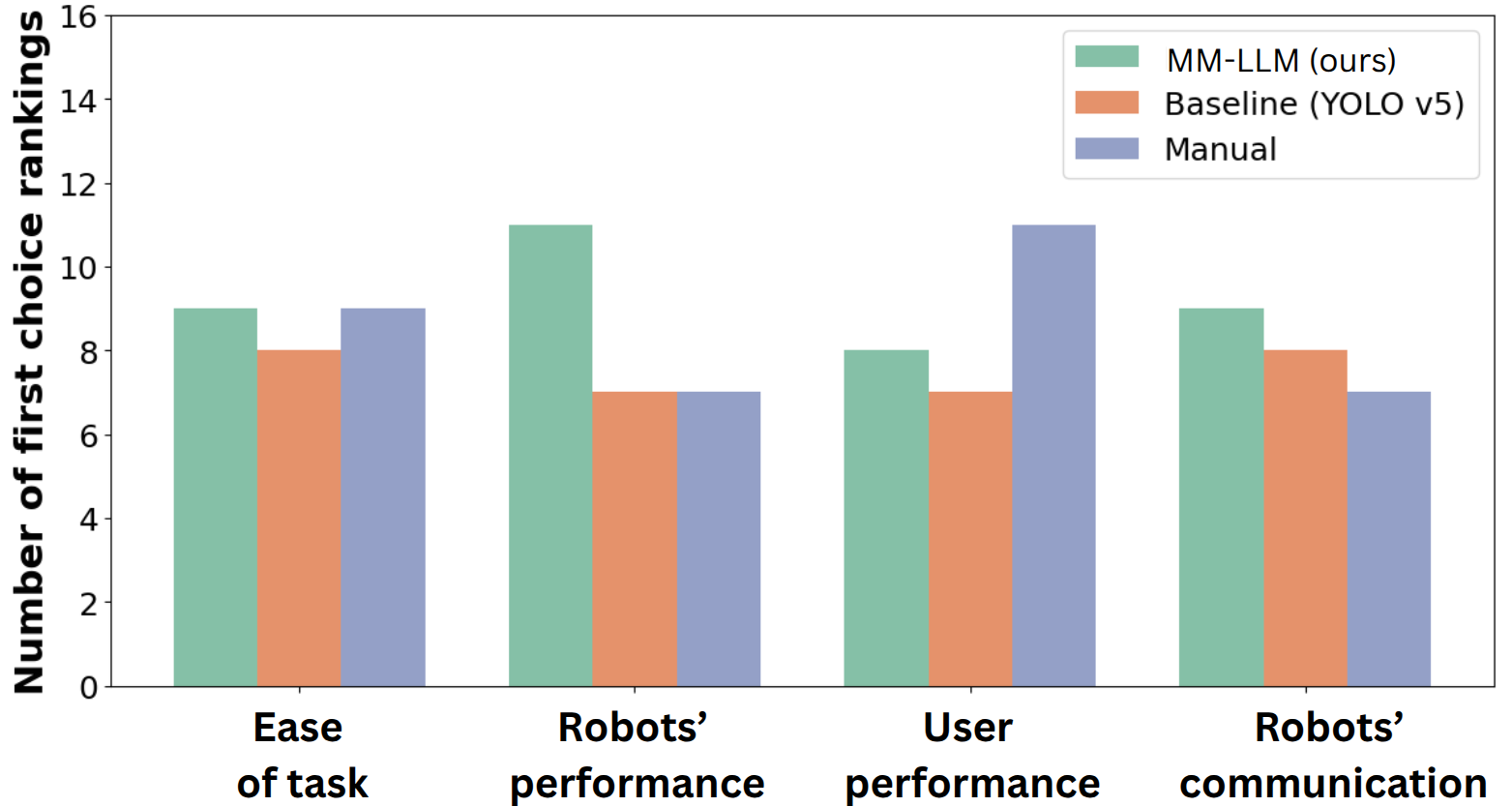}
    \caption{Results of a post-experiment survey asking participants to rank the three conditions.}
    \label{fig:rankings_barplots}
    \vspace{-2mm}
\end{figure}

Fig. \ref{fig:SAGAT_boxplots} shows that total SAGAT scores differed across conditions ($F(2,62)=3.80$, $p=0.028$, $\eta_p^2=0.109$). The language-guided condition produced higher total SAGAT scores ($40.6\pm16.3\%$) than the baseline ($31.8\pm16.7\%$;95\% CI $[1.76,15.81]$, $d_z=0.45$, $p_{\mathrm{adj}}=0.048$). This provides limited evidence of improved overall situation awareness. The manual condition achieved $35.1\pm11.5\%$, with neither comparison against an autonomous condition reaching statistical significance. Exploratory analysis identified an SA2 condition effect after correction across the three SAGAT levels ($p_{\mathrm{adj}}=0.018$), but the corresponding Friedman robustness check did not reach significance even before across-level correction ($p=0.057$). This finding was therefore sensitive to the analysis method. No NASA-TLX dimension showed a significant condition effect after correction across the six dimensions. The post-experiment rankings (Fig.~\ref{fig:rankings_barplots}) also suggest a distinction between objective performance and participants' perceptions: despite lower artifact-reporting recall in the manual condition, more participants ranked their own performance highest in that condition. Participants generally ranked perceived robot performance and communication quality higher with the language-guided method.

For all metrics, a linear mixed-effects model was used to evaluate potential ordering effects. Two metrics showed a significant impact of order: SAGAT level 3 (projection) and NASA-TLX ‘success’. For SAGAT level 3, participants achieved similar average scores in their first two scenarios (24\% and 25\%, respectively), but substantially higher scores in the third scenario (38\%), suggesting improvement over time. This ordering effect may have contributed to the lack of significant differences at individual SA levels, particularly for projection, as improvements over time likely reflect participants learning to anticipate events rather than effects specific to the detection method. For NASA-TLX success, participants rated their own success higher in later scenarios (average of 8.3 and 8.4 for the second and third scenarios, compared with 10.4 for the first; note that lower scores indicate greater perceived success). In both cases, performance improvements in later runs likely reflected a learning effect, with participants better predicting expected events and task outcomes.

The results strongly support H1 and H2, with the language-guided method achieving higher recall and precision and significantly improved artifact reporting accuracy compared to the baseline. H3 was partially supported, with limited evidence of higher total SAGAT scores. H4 was not supported, as no statistically significant condition effects were detected for the six NASA-TLX dimensions after correction across dimensions. Participant feedback suggests that automated detection introduced verification demands alongside its support for artifact identification. As one participant explained, ``instead of taking part of the job off you, it is actually adding an additional task (approving the detections).'' Participants still needed to monitor camera feeds to maintain situation awareness while also inspecting and validating alerts. These demands may have offset potential workload benefits from reduced manual visual search. Alert frequency, interface design, and limited familiarity or training may also have contributed, although the study did not isolate these factors and cannot establish whether the result reflects a fundamental limitation of autonomous event detection. However, the language-guided method significantly improved task performance without a statistically detected increase in subjective workload. This suggests a potential benefit for task efficiency, although workload equivalence was not established.

\section{Autonomous event class generation using SubT Challenge data} \label{Sec: offline analysis}
While the user study evaluated system performance with hand-crafted event classes in a simulation environment, the second experiment evaluated automated event class generation and detection on real-world data from the DARPA SubT Challenge \cite{Kottege2024}. Videos from the camera feeds of four ground robots in the final prize run were sampled at 1 Hz to create a dataset of 12,600 images, including 27 artifact sequences spanning the evaluated artifact classes and 11,503 images containing no artifacts. Unlike the controlled simulation, this data introduced poor lighting, clutter, and occlusion, making artifact detection more challenging. To investigate event class formulation without user fine-tuning, three approaches were tested: (i) short descriptions of colour, form, position, and environment, with three generic exclusionary classes (re-creating the class structure used in the user study); (ii) long descriptions based on DARPA’s artifact specifications \cite{DARPA2021}, averaging $\sim$100 words with detailed visual and contextual attributes; and (iii) LLM-generated classes, where the DARPA specifications were provided to ChatGPT to create inclusionary and exclusionary classes tailored to the artifacts and environment, as per the method outlined in Section \ref{section:event class formulation}. For example, a short-form class description was “Red fire extinguisher with white label on a wall in underground cave/tunnels”, while the DARPA-based and LLM-generated descriptions incorporated substantially more visual and contextual detail, with the LLM-generated approach additionally producing exclusionary classes describing common non-artifact structures. From the descriptions provided by DARPA, four artifacts were selected that could be detected visually and were given entirely linguistic descriptions (without reference to an image): backpacks, drills, fire extinguishers, and survivors.

\begin{figure}[t]
    \centering
    \includegraphics[width=\linewidth]{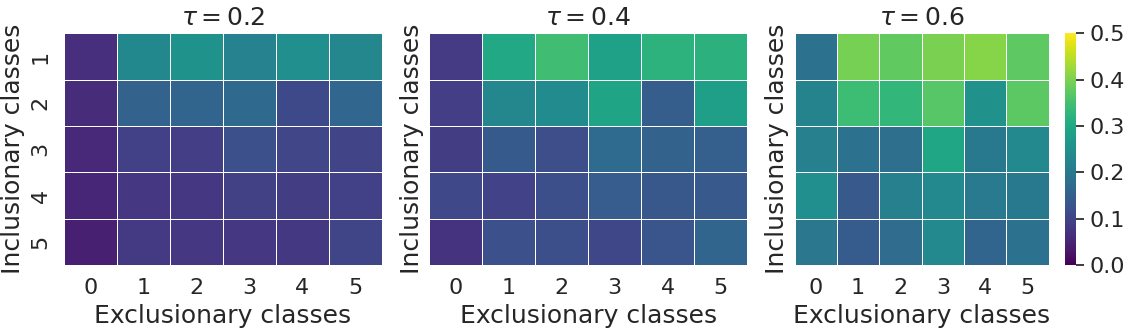}
    \caption{Sensitivity to event-class composition at confidence thresholds $\tau=0.2$, $0.4$, and $0.6$. Cells show mean F1 across ten independently generated class sets, varying inclusionary descriptions per artifact ($N_I=1$--$5$) and artifact-specific exclusionary descriptions per artifact ($N_E=0$--$5$). All configurations additionally contain five fixed environmental exclusionary descriptions.}
    \label{fig:study2_f1_heatmap}
    \vspace{-2mm}
\end{figure}

Before comparing GPT-generated event classes with alternative prompting strategies and a pre-trained baseline detector, we examined sensitivity to class-set composition and confidence threshold. The number of inclusionary descriptions per artifact was varied from $N_I=1$--$5$, the number of artifact-specific exclusionary descriptions from $N_E=0$--$5$, and the confidence threshold from $\tau=0.1$--$0.9$. Five fixed environmental exclusionary descriptions were retained in all configurations; thus, $N_E=0$ denotes the use of only these fixed exclusions. Each configuration was evaluated across ten independently generated GPT class sets. Fig.~\ref{fig:study2_f1_heatmap} summarises mean F1 scores at three representative thresholds. Increasing inclusionary count generally favoured recall at the expense of precision, while artifact-specific exclusionary descriptions generally improved precision relative to using only the fixed environmental exclusions. For example, at $N_I=2$ and $\tau=0.3$, adding one artifact-specific exclusionary class per artifact increased mean precision from 0.037 to 0.107, with similar recall (0.878 versus 0.889). These effects were not monotonic, and additional exclusionary descriptions did not consistently improve performance. Higher thresholds generally increased precision at the cost of recall. The highest F1 scores were concentrated around small inclusionary class sets, demonstrating that class-set composition and threshold must be considered jointly.

Because event classes are generated stochastically, we also examined reliability across GPT generations. Recall was comparatively stable at low-to-moderate thresholds but became more variable at higher thresholds. Configuration selection therefore considered both discrimination and reliable attainment of a high-recall operating criterion (\(R \geq 0.8\)), selected to reflect the importance of limiting missed targets in SAR, rather than peak F1 alone. Although some single-inclusionary configurations achieved higher peak scores, they met this criterion in only 60\% of generations, compared with approximately 90\% for configurations with two inclusionary descriptions. We consequently selected two inclusionary and one to three artifact-specific exclusionary descriptions per artifact as a supported operating region, using $N_I=2,N_E=3$ for the subsequent comparison. These findings concern repeated generation from fixed specifications; robustness to differences in user-provided specifications was not evaluated. 

At $N_I=2,N_E=3$, target observations had larger inclusionary--exclusionary cosine margins than no-target observations (0.069 versus 0.045). Exclusionary descriptions were also more diverse than inclusionary descriptions (within-set similarity: 0.681 versus 0.875), while their centroid similarity was 0.743. Thus, the exclusions represent diverse, target-related alternatives rather than the overall negative distribution.

A limited encoder ablation using OpenAI CLIP ViT-L/14~\cite{Radford2021} with the selected class configuration produced a similar threshold-dependent precision--recall profile but consistently lower precision than LanguageBind, indicating that the formulation can be applied with another contrastive encoder while performance remains model-dependent.

We hypothesised that (H5) more detailed, long-form artifact descriptions will achieve higher recall and precision than short-form descriptions; (H6) LLM-generated event classes will produce higher precision than both short-form and long-form manual descriptions by effectively filtering false positives through richer exclusionary descriptions, while maintaining comparable recall; and (H7) language-guided detection, using LLM-generated event classes, will achieve comparable detection performance to the fine-tuned baseline detector trained for the SubT Challenge \cite{Kottege2024}, without requiring task-specific fine-tuning.

\subsection{Comparisons between prompt strategies and with baseline detector performance}
\label{subsec:study2_results}

\begin{figure}[t]
    \centering
    \includegraphics[width=8.5cm]{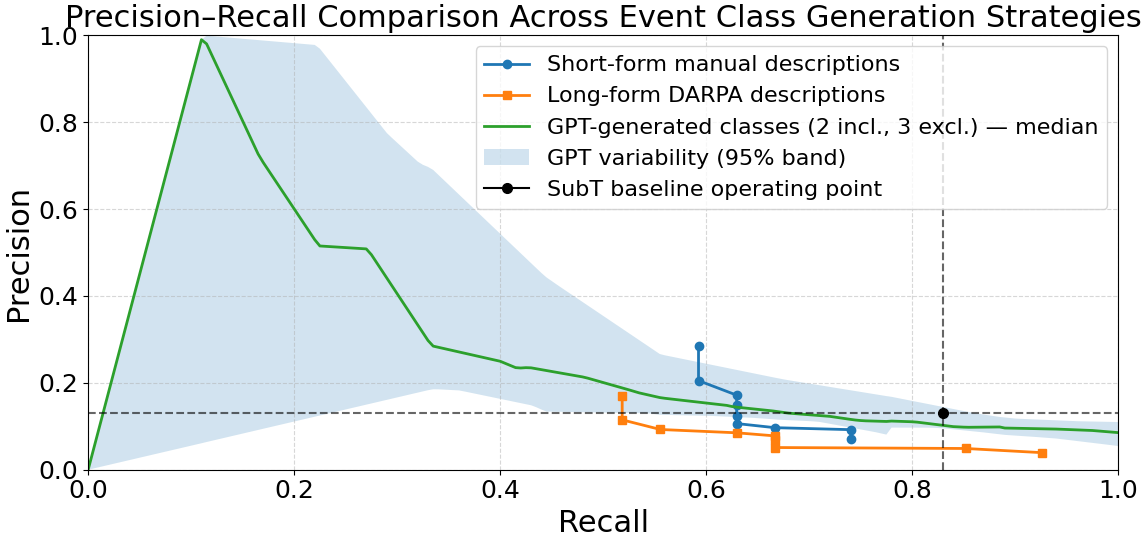}
    \caption{Precision–recall comparison across event class generation strategies. The curve corresponding to GPT-generated event classes shows the median performance across ten independent GPT class-generation runs, with the shaded region indicating the 95\% confidence band. The SubT baseline detector operating point for the given artifacts \cite{Kottege2024} is shown for reference.}
    \label{fig:study2_prompting_pr_curves}
    \vspace{-2mm}
\end{figure}

Fig.~\ref{fig:study2_prompting_pr_curves} compares precision–recall behaviour across prompting strategies. Short-form manual descriptions provide moderate precision but saturate at lower recall, indicating limited semantic coverage. Long-form descriptions expand recall but incur substantial precision loss, suggesting that increasing descriptive richness alone produces a diffuse semantic matching space prone to false positives. In contrast, GPT-generated event classes achieve a more favourable precision–recall trade-off across nearly the entire operating range. At task-relevant recall levels ($R \gtrsim 0.8$), the GPT-based approach consistently attains higher precision than either manual strategy while also supporting higher maximum recall. These gains arise from decomposing event definitions into multiple inclusionary descriptions that expand semantic coverage, alongside exclusionary descriptions that suppress common confounding patterns. Fig.~\ref{fig:study2_prompting_pr_curves} also shows the reported operating point of the SubT baseline detector \cite{Kottege2024}. GPT-generated classes achieved a comparable precision--recall balance in the high-recall regime relevant to SAR; this comparison is restricted to that operating point because the baseline's full precision--recall curve was unavailable. The shaded region in Fig.~\ref{fig:study2_prompting_pr_curves} indicates variability across independent GPT class-generation runs, which is limited in the desirable high-recall region.

Overall, H5 was partially supported: long-form descriptions increased recall relative to short-form descriptions, but did not consistently improve precision. H6 was supported, as autonomously generated inclusionary and exclusionary class sets achieved a more favourable precision–recall trade-off than either manual strategy, particularly in the high-recall regime. H7 was supported at the reported SubT baseline operating point, where GPT-generated classes achieved comparable performance without requiring task-specific fine-tuning.

\section{Discussion}
\label{section discussion}

This paper evaluated language-guided event detection through a simulated user study and an offline analysis of real-world robot observations. 

Using fixed researcher-authored classes during the user study, the language-guided method improved detection and artifact-reporting performance relative to the baseline, with limited evidence of higher overall SA. Task performance improved without a detected difference in subjective workload, suggesting a potential efficiency benefit, although workload equivalence was not established. Despite substantially lower artifact-reporting recall, some participants perceived the manual condition as simpler, highlighting the importance of interface design and trust calibration in supervised automation.

The offline study evaluated LLM-generated classes on real-world observations. Long-form manual descriptions expanded semantic coverage compared to short-form classes but introduced false positives, whereas LLM-generated inclusionary and exclusionary classes produced a more favourable precision--recall trade-off and stable performance across generations in the high-recall region. By predicting potential false positive, this method was able to improve precision while maintaining strong recall. GPT-generated classes also achieved performance comparable to the reported SubT baseline operating point. Alongside this performance, the language-guided framework provides semantic flexibility: event classes can be revised without model retraining as mission priorities change. However, update frequency and online sensitivity were not evaluated, and changes to class-set composition may require threshold recalibration. Consolidating semantically redundant descriptions before softmax normalisation may also limit their disproportionate influence on detection scores.

Several further limitations warrant consideration. The simulated environment was controlled and visually homogeneous, potentially inflating detection reliability relative to real-world deployments. The real-world dataset exhibited greater visual variability and lower detection performance. Illustrative failures included false alerts involving visually similar objects or environmental content and missed detections of small or distant artifacts, suggesting possible visual or semantic confounds and limited target detail. The fixed-encoder comparisons in Section~\ref{Sec: offline analysis} establish that class formulation affects performance, but individual errors may arise from the descriptions, their representation by the encoder, or their interaction; the present analysis does not quantify their relative contributions. 

Observations are classified independently; future work could use score trends to detect temporal changes or retain evidence of events during temporary occlusion. The complete workflow from participant-provided specifications through LLM class generation to supervisory outcomes was not evaluated end-to-end, leaving its effects on detection performance, workload, and trust unexplored. Furthermore, exclusionary class generation was not grounded in specific environmental descriptions, limiting their effectiveness for precision improvement. Future work should integrate autonomous class generation into interactive physical-robot studies to examine longer-term effects on operator cognition, trust, and decision-making, and evaluate adaptability to new environments and tasks. Finally, while the model supports multimodal inputs, the experiments utilised only RGB imagery; extending to additional modalities remains an important direction for validating the full multimodal capabilities of the approach.

\section{Conclusion} \label{section conclusion}
This paper presented a language-guided approach to event detection for multirobot supervision, using a multimodal contrastive encoder with inclusionary and exclusionary descriptions. Evaluated using RGB observations, the simulated user study demonstrated improved artifact-reporting performance and limited evidence of higher overall situational awareness, without a detected increase in subjective workload. The offline dataset analysis showed that LLM-generated classes achieved a more favourable precision--recall trade-off than manual descriptions and performance comparable to the reported SubT baseline operating point. The framework supports language-defined event categories without task-specific model retraining. Future work will evaluate online class adaptation in physical-robot studies, extend the approach to additional sensing modalities, and investigate how interface design and trust calibration influence operator reliance.

\bibliographystyle{IEEEtran}
\bibliography{export}

\end{document}